\RequirePackage[T1]{fontenc}
\documentclass[10pt,final]{ieeeconf}
\usepackage{booktabs,tikz,graphicx,amssymb}
\makeatletter

\author{%
  Kaiwen Wang\textsuperscript{1,*}\quad
  Kaili Zheng\textsuperscript{1,*}\quad
  Wei Hu\textsuperscript{1}\quad
  Yiming Shi\textsuperscript{1}\quad
  Chenyi Guo\textsuperscript{1,\textdagger}\quad
  Ji Wu\textsuperscript{1,2,3,\textdagger}\\[4pt]
  {\small \textsuperscript{1}Department of Electronic Engineering, Tsinghua University
   \qquad \textsuperscript{2}College of AI, Tsinghua University}\\
  {\small \textsuperscript{3}Beijing National Research Center for Information Science and Technology}\\[2pt]
  {\small\ttfamily
    \{\href{mailto:wkw23@mails.tsinghua.edu.cn}{wkw23},\href{mailto:zkl25@mails.tsinghua.edu.cn}{zkl25},\href{mailto:huw26@mails.tsinghua.edu.cn}{huw26},\href{mailto:sym23@mails.tsinghua.edu.cn}{sym23}\}@mails.tsinghua.edu.cn}\\
  {\small\ttfamily
    \href{mailto:guochy@mail.tsinghua.edu.cn}{guochy@mail.tsinghua.edu.cn}\quad
    \href{mailto:wuji_ee@tsinghua.edu.cn}{wuji\_ee@tsinghua.edu.cn}}\\[2pt]
  {\small \textsuperscript{*}Equal contribution.\qquad
   \textsuperscript{\textdagger}Corresponding authors.}%
}
\newcommand{\paperAuthorNames}{Kaiwen Wang, Kaili Zheng, Wei Hu, Yiming Shi, Chenyi Guo, Ji Wu}
\hypersetup{pdfauthor={\paperAuthorNames}}

\let\ieeeconf@pdfauthor\paperAuthorNames
\let\preprintnames\@author
\renewcommand{\ieeeconf@printtitleblock}{\begingroup\centering\large\preprintnames\par\endgroup}
\makeatother
\definecolor{sea}{HTML}{2257B8}
\definecolor{rust}{HTML}{39734E}
\definecolor{ink}{HTML}{212126}
\newcommand{\norm}[1]{\lVert #1\rVert}
\newcommand{\avg}[1]{\left\langle #1\right\rangle}
\title{STOMP: Selective Transfer of Motion Priors\texorpdfstring{\\}{ }for Monocular and Multi-View Human Motion Capture}
\AtBeginDocument{\hypersetup{pdfkeywords={motion priors, human motion capture, foot support, monocular reconstruction, multi-view fitting}}}
\begin{document}
\maketitle
\begin{abstract}
Vision-based motion capture brings 3D movement analysis to everyday sports settings. A single camera can capture an athlete's posture clearly while leaving motion in depth ambiguous. Video-conditioned motion models can recover plausible trajectories while missing details of the observed pose. We introduce STOMP, which selectively transfers motion priors from a frozen model to a body fitted to the images. Predicted foot support constrains translation during stance. Predicted pelvis displacements guide depth refinement. The same framework extends naturally to multiple cameras by incorporating geometric constraints from additional views. Compared with temporal SMPL fitting, our method reduces foot sliding on EgoHumans and Harmony4D by 52.3\% with one camera and 19.4\% with four. Monocular world-space acceleration error decreases by 23.6\% across these datasets and by 26.7\% on Human-M3 basketball videos.
\mbox{Code: \url{https://github.com/gouba2333/STOMP}.}
\end{abstract}

\section{Introduction}
Vision-based motion capture reconstructs human movement from video for applications such as character animation, sports analysis and 3D replay~\cite{wham,sparse}. These applications require both accurate body poses and a consistent trajectory through the scene~\cite{glamr,slahmr}. Even when individual poses match the video closely, errors in the trajectory can distort the distance a person travels and the speed at which they move.

In sports, video from one or a few cameras offers a practical way to study how athletes accelerate, stop and change direction during training and competition~\cite{opencap}. How accurately we can measure these movements depends in part on the viewing angle. An athlete running toward a camera can cover several meters while remaining near the same point in the image~\cite{prohmr}. A side view makes the distance traveled much easier to judge.

\begin{figure}[t]
\centering
\includegraphics[width=\columnwidth]{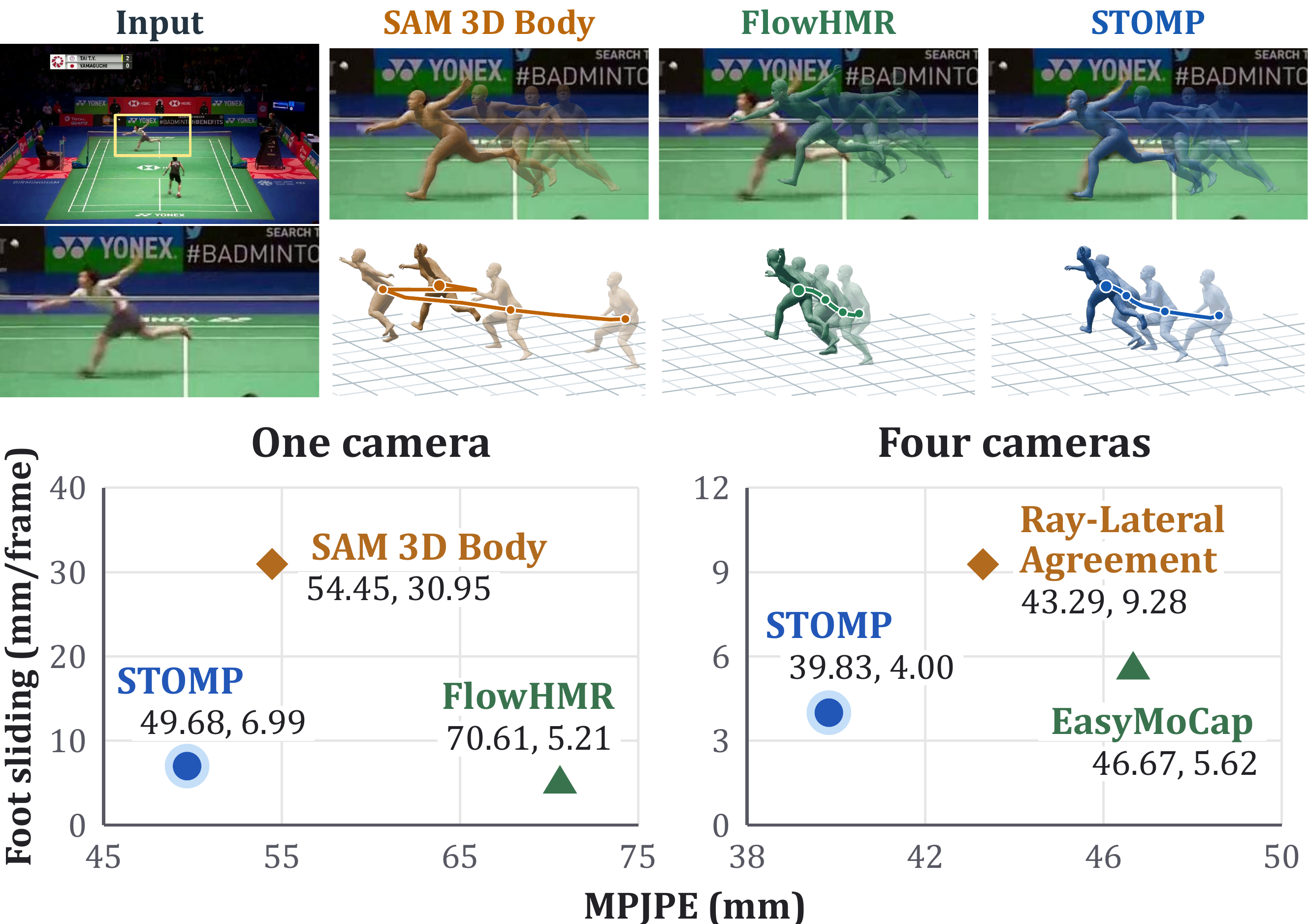}
\caption{\textbf{Top.} A badminton return. Colored curves in the 3D views trace the path of the pelvis. \textbf{Bottom.} Mean errors on EgoHumans and Harmony4D. Lower left is better.}
\label{fig:fit}
\end{figure}

Recent single-image models recover detailed body poses across a wide range of activities~\cite{hmr,sam}. SAM 3D Body~\cite{sam}, in particular, achieves strong 2D alignment between projected body keypoints and the observed person. Even a close match in the image plane leaves uncertainty along the viewing ray. Frame-to-frame depth errors can therefore make a stationary foot appear to drift in 3D. Temporal smoothing~\cite{smoothnet} can suppress jitter, but it can also soften rapid changes in motion.

Video-conditioned motion models learn how poses evolve over time~\cite{wham,gv,flow}. In a badminton lunge, for example, a motion model can keep the supporting foot steady yet underestimate how far the other foot reaches. A single-image estimator may capture the full stride while allowing the supporting foot to drift. We observe this trade-off in Fig.~\ref{fig:fit}. FlowHMR~\cite{flow} produces less foot sliding, while SAM 3D Body~\cite{sam} gives more accurate poses.

Translating the generated body can align one foot with the image, but it cannot change the distance between the feet. We propose STOMP (Selective Transfer of Motion Priors), which fits the pose to the available views and draws two cues from a frozen motion model. Both cues describe how the body moves without specifying where the athlete starts or how far the legs reach.

The first is \emph{foot support}. We use the predicted timing of support to constrain the velocity of the corresponding foot region on the fitted body. During stance, the pelvis can continue forward while the foot stays planted. For the foot to remain fixed in the scene, its backward movement relative to the pelvis must match the forward movement of the pelvis. The motion model indicates when this relation holds. The fitted leg constrains how far the pelvis moves.

The second is \emph{pelvis displacement}. Between stances, the feet provide little guidance about translation. We use the motion model to estimate how far the pelvis travels over short intervals. This lets us bring visual estimates from different frames to a common instant before combining them. Each local estimate remains anchored to the video, even if the model misjudges the total distance traveled.

As we add cameras, we continue to extract both cues from the same video. Moving the pelvis along the primary viewing ray preserves its projection in that image but can shift it substantially in a side view. We use the size of this projected shift to limit depth corrections. This allows a complementary view to constrain the reconstruction more strongly than another camera looking in nearly the same direction.

We evaluate STOMP on EgoHumans~\cite{ego}, Harmony4D~\cite{harmony} and Human-M3~\cite{humanm}. With one camera, predicted displacements improve velocity estimates most during rapid motion toward or away from the camera. As more views constrain depth, the benefit of displacement diminishes, while support continues to reduce foot sliding.

\section{Related Work}
\textbf{Visual body fitting.}
Monocular methods fit bodies to detections~\cite{smplify}, regress parameters~\cite{hmr1,mahmr} or train with fitting in the loop~\cite{hmrfit}. Dense cues constrain the surface beyond joint locations~\cite{dense,sam}. Cross-view matching~\cite{multi} enables triangulation~\cite{learn} and fitting~\cite{easy}. Other methods fuse estimates~\cite{sparse,rla} or refine monocular predictions across views~\cite{xie}. BundleMoCap~\cite{bundle} interpolates latent keyframes. MAMMA~\cite{mamma} predicts dense landmarks, visibility, uncertainty and contact.

\textbf{Motion priors for reconstruction.}
Learned priors capture pose uncertainty~\cite{prohmr}, transitions~\cite{humor} or motion sequences~\cite{vibe}. GLAMR~\cite{glamr} uses trajectories predicted from local motion as anchors for global optimization. SLAHMR~\cite{slahmr} combines camera motion and human motion priors to recover scene scale and trajectories. We use predicted pelvis displacements to compare visual depth estimates at a common instant, independent of the trajectory origin.

\textbf{Foot support and translation.}
Footplant constraints reduce sliding in motion editing~\cite{skate} and physics-based capture~\cite{physcap}. Rempe et al.~\cite{contact} predict contact timing for dynamics optimization. WHAM~\cite{wham} and GVHMR~\cite{gv} refine trajectories using foot contact and joint stationarity, respectively. ExMR~\cite{exmr} refines hand and foot rotations. We use FlowHMR~\cite{flow}, trained with simulation feedback, to estimate when each foot region is stationary. Applying these weights to a separate visual fit lets the fitted body take a different stride.

\section{The STOMP Framework}
\begin{figure}[t]
\centering
\includegraphics[width=\columnwidth]{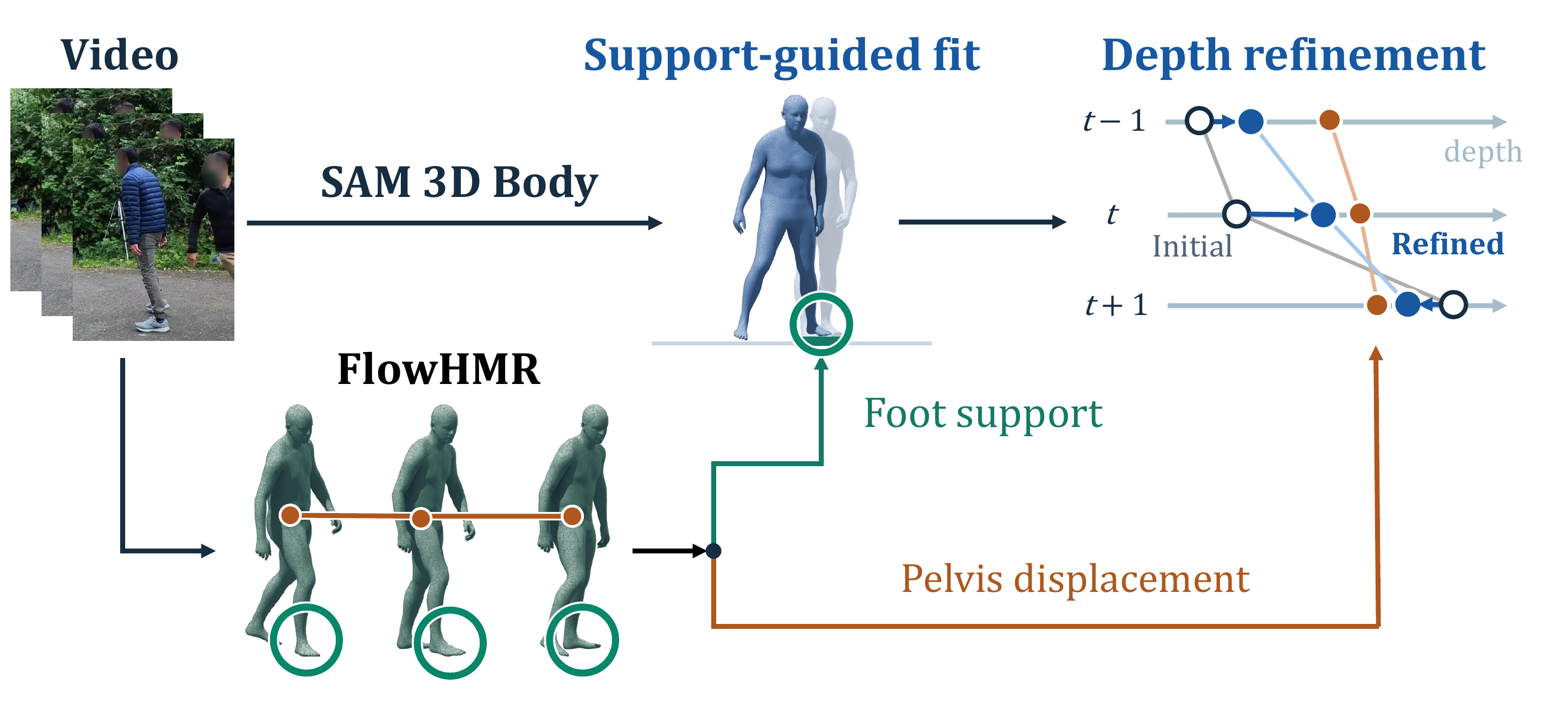}
\caption{Overview of STOMP. FlowHMR supplies support (green) and pelvis motion (orange). Support constrains the fit and its refinement. For each target time $t$, predicted displacements bring visual estimates to $t$ before we refine depth along the viewing ray (open to blue markers).}
\label{fig:pipeline}
\end{figure}
\textbf{Overview.}
We fit one body per person to a calibrated video or a synchronized set of views (Fig.~\ref{fig:pipeline}). We initialize SMPL~\cite{smpl} from each person's SAM 3D Body (SAM3DB)~\cite{sam} meshes with one shape per window, yielding initial poses and translations (Init). In one view, body size and translation estimates supply metric scale. Extrinsics place the body in the scene.

We run FlowHMR~\cite{flow} once per person and window on the primary video. Support from the generated feet guides the temporal fit. We then refine depth at fixed pose. One rotation per window, estimated from centered hips and shoulders, aligns the predicted pelvis trajectory $F_t$ with the visual fit. Only differences of $F_t$ enter the optimization.

\subsection{Transferring foot support}
\textbf{Regional support weights.}
During push-off, the heel can lift while the forefoot stays planted. We score each region separately. For person $i$, time $t$ and region $r$, let $s_{itr}$ measure vertex speed and $h_{itr}$ the mean height above a local floor estimated from the predicted mesh during slow motion. We set
\begin{equation}
 q_{itr}=\mathbf{1}\{h_{itr}\in\mathcal H\}
       \max\!\left(1-\frac{s_{itr}}{v_{\max}},0\right).
 \label{eq:weight}
\end{equation}
A swinging foot can pass close to the floor. Within $\mathcal H=[-3,5]$ cm, weight falls linearly to zero at $v_{\max}=1$ m/s. If the local floor estimate fails, we weight all foot regions uniformly during fitting and omit support coupling during refinement.

\textbf{Translation during stance.}
Let $R_t$ be the visual pelvis and $X_{tk}$ the offset of a foot point in world axes, omitting the person index. Its world velocity is $v_{tk}=(R_t-R_{t-1}+X_{tk}-X_{t-1,k})/\Delta t$. During stance, pelvis motion compensates for the relative motion of the foot. This constrains translation without prescribing a landing position. We use the Huber penalty~\cite{huber} $\rho$ and speed scale $v_s$,
\begin{equation}
 L_{\rm foot}=\lambda_s
 \frac{\sum_{i,t,k} b_{itk}\,\rho(\norm{v_{itk}}/v_s)}
 {\max(1,\sum_{i,t,k} b_{itk})}.
 \label{eq:foot}
\end{equation}
The weight $b_{itk}$ equals $q_{itr}$ at the heel. The two forefoot points split their regional weight equally. We normalize over all people and valid intervals in the window.

\subsection{Refining depth with predicted pelvis motion}
\textbf{From displacement to depth.}
At the deepest point of a lunge toward the camera, the pelvis is closer than in the surrounding frames. A median of their depths can shorten the lunge. Instead, each fitted position $R_j$ predicts the pelvis at time $t$ by adding $F_t-F_j$. The unknown origin of $F$ cancels. Let $Z_t$ denote optical-axis depth in the primary camera and $d_t$ the unit ray from that camera to $R_t$. The target correction $r_t$ satisfies
\begin{equation}
 Z_t(R_t+r_t d_t)=
 \underset{j\in\mathcal N_t}{\mathrm{median}}\ Z_t(R_j+F_t-F_j).
 \label{eq:transport}
\end{equation}
$\mathcal N_t$ includes $t$ and frames within 0.25 s on either side in the same window and uninterrupted primary track. We skip refinement where the primary observation is missing. If the fitted and predicted paths differ only by a constant offset, $r_t=0$ even during rapid motion.

\textbf{Sensitivity to other views.}
Moving along $d_t$ preserves the pelvis projection in the primary view but can shift it in other views. We measure this sensitivity by $h_t=L^2d_t^\top H_t d_t$, where $H_t$ approximates the translation curvature of the other views' reprojection terms (Sec.~\ref{sec:fit}). We fix Jacobians and robust weights at initialization. The scale $L$ is the median sum of both leg lengths times $\Delta t/(1\,\mathrm{s})$. With only the primary view, $h_t=0$.

\textbf{Keeping support during refinement.}
Refining depth independently in each frame can displace a planted foot. We couple consecutive corrections during support and retain the pelvis acceleration penalty with weight $\lambda_r$. For a window of $T$ frames, set $\bar R_t=R_t+c_td_t$ and minimize
\begin{equation}
\begin{aligned}
 &\tfrac12\sum_t\big[(c_t-r_t)^2+h_t c_t^2+w_t(c_t-c_{t-1})^2\big]\\
 &\quad+\lambda_r L^2\tfrac{T}{T-2}\sum_t\norm{\ddot{\bar R}_t}^2 .
\end{aligned}
 \label{eq:transfer}
\end{equation}
We set $w_t=p_t/\max(1-p_t,\epsilon)$ with $p_t=\max_r q_{itr}/(1+(d_t^\top(R_t-R_{t-1})/L)^2)$ to weaken coupling across large depth jumps. Here $\epsilon$ is machine precision. Solving the pentadiagonal system gives a translation $c_td_t$ that we apply to every joint.

\subsection{Temporal SMPL fitting}
\label{sec:fit}
We jointly fit all frames in a window. For each camera $c$, we match projections $u$ of SMPL surface samples to image points $y$ obtained by projecting corresponding points on the SAM3DB mesh. Let $D_t x=x_t-(x_{t-1}+x_{t+1})/2$. We penalize reprojection error and abrupt image motion over $K$ cameras,
\begin{equation}
 L_{\rm image}=\frac1K\sum_{c=1}^K
 \avg{\rho(\norm{u-y}/S)+m\,\rho(\norm{D_tu}/S)}_{w,c}.
 \label{eq:image}
\end{equation}
Here $S$ is a pixel tolerance, $w$ weights observed points and $m$ requires valid neighbors in the same view.

Let $X_{tj}$ denote the offset of joint $j$ from the pelvis. Smoothing world joints $R_t+X_{tj}$ couples every joint to the same translation. Pelvis and foot-offset accelerations can cancel during stance and reinforce each other during swing. We regularize pelvis translation and joint offsets separately,
\begin{equation}
 L_{\rm motion}=\lambda_r\avg{\norm{\ddot R_t}^2}
   +\avg{\rho(\norm{D_tX_{tj}}/\ell_t)} .
\end{equation}
We average over people, time and 21 joint offsets. The metric tolerance $\ell_t$ corresponds to $S$ at pelvis depth. From Init, the temporal fit minimizes $L_{\rm image}+L_{\rm motion}+L_{\rm rot}+L_{\rm depth}$, where $L_{\rm depth}$ constrains pelvis-relative joint depths in one view. We add $L_{\rm foot}$ during fitting and refine pelvis depth at fixed pose with Eq.~\eqref{eq:transfer}.

For each frame with at least two usable views, we estimate a translation from 12 joint projections. We shift each continuous track by the componentwise median of its translations. This constant shift preserves velocities. Tracks without estimates stay fixed.

\section{Experiments}
\subsection{Data and protocol}
On EgoHumans~\cite{ego} and Harmony4D~\cite{harmony}, we use external views with supplied boxes and identities. The released SMPL fits serve as reference. We exclude sequences listed in public SAM3DB training metadata. We report 13 EgoHumans test sequences separately from 24 training-split badminton sequences and evaluate 36 Harmony4D sequences.

Each sequence has two camera layouts. Starting from different primary views, we add cameras with complementary viewing directions. We weight layouts and sequences equally.

\begin{table*}[t]
\centering
\caption{W-MPJPE and W-Accel measure world errors without alignment to ground truth. MPJPE and Accel are pelvis-relative. Positions use mm, accelerations m/s$^2$ and foot sliding (FS) mm/frame. Dashes indicate no shared scene origin. Tables 1--4 mark the \textbf{best} and \underline{second-best} values including ties at displayed precision. We rank both groups together per camera count. Lower is better.}
\label{tab:systems}
\footnotesize
\setlength{\tabcolsep}{1pt}
\begin{tabular*}{\textwidth}{@{\extracolsep{\fill}}l*{5}{r}@{\hspace{6pt}}*{5}{r}@{\hspace{6pt}}*{5}{r}@{}}
\toprule
& \multicolumn{5}{c}{EgoHumans test (13)} & \multicolumn{5}{c}{EgoHumans badminton (24)} & \multicolumn{5}{c}{Harmony4D (36)}\\
\cmidrule(lr){2-6}\cmidrule(lr){7-11}\cmidrule(lr){12-16}
Method & W-MPJPE & MPJPE & W-Accel & Accel & FS & W-MPJPE & MPJPE & W-Accel & Accel & FS & W-MPJPE & MPJPE & W-Accel & Accel & FS\\
\midrule
\multicolumn{16}{@{}l}{\textit{One camera $\cdot$ separate pose predictions}} \\
HMR 2.0 & 337.99 & 118.79 & 31.241 & 11.183 & 44.20 & 345.44 & 122.42 & 57.109 & 12.449 & 80.69 & 270.98 & 104.39 & 36.517 & 17.008 & 59.44 \\
WHAM (camera) & 264.05 & 98.86 & 20.378 & 5.956 & 23.11 & 286.28 & 83.77 & 26.284 & 4.823 & 40.30 & 234.42 & 82.82 & 18.749 & 6.323 & 34.34 \\
GVHMR (global) & -- & 98.80 & 7.193 & 5.250 & \underline{5.31} & -- & 64.38 & 5.200 & 3.440 & \underline{5.00} & -- & 73.81 & 6.269 & 4.635 & \underline{7.90} \\
ExMR (global) & -- & 87.27 & \underline{6.311} & 4.721 & 5.89 & -- & 59.37 & \underline{4.128} & 2.962 & 7.70 & -- & 72.02 & 4.769 & 3.886 & 10.48 \\
FlowHMR (global) & -- & 80.80 & \textbf{6.001} & 4.772 & \textbf{3.49} & -- & 57.14 & \textbf{3.849} & 3.138 & \textbf{4.40} & -- & 75.90 & \textbf{4.156} & \textbf{3.691} & \textbf{6.37} \\
\quad + 2D fit & 209.76 & 80.80 & 8.982 & 4.772 & 15.10 & 348.04 & 57.14 & 8.919 & 3.138 & 21.29 & 269.04 & 75.90 & 6.758 & \textbf{3.691} & 19.82 \\
\addlinespace[1.5pt]
\multicolumn{16}{@{}l}{\textit{One camera $\cdot$ shared SAM3DB meshes}} \\
SAM 3D Body & 115.70 & 80.75 & 23.925 & 9.928 & 27.17 & 97.78 & 41.93 & 28.709 & 8.684 & 32.22 & 152.47 & 53.29 & 21.664 & 12.301 & 31.47 \\
Init {\scriptsize(SAM3DB + SMPL fit)} & \underline{114.06} & 77.36 & 24.209 & 9.609 & 27.54 & 95.75 & 37.38 & 28.721 & 8.623 & 32.20 & 151.50 & 50.38 & 21.506 & 11.243 & 30.60 \\
Init + SmoothNet & 116.38 & 80.53 & 9.169 & 5.856 & 15.76 & 95.68 & 43.07 & 7.444 & 3.335 & 16.28 & 151.61 & 53.38 & 6.310 & 4.094 & 17.44 \\
Init + temporal fit & 114.73 & \textbf{76.86} & 8.643 & \textbf{4.588} & 13.96 & \underline{93.34} & \textbf{36.69} & 7.017 & \textbf{2.911} & 14.05 & \underline{142.81} & \underline{48.54} & 5.985 & \underline{3.749} & 15.32 \\
\textbf{STOMP} & \textbf{108.44} & \underline{76.98} & 7.111 & \underline{4.626} & 6.55 & \textbf{83.72} & \underline{36.70} & 4.844 & \underline{2.940} & 5.72 & \textbf{139.02} & \textbf{48.47} & \underline{4.735} & 3.751 & 7.99 \\
\midrule
\multicolumn{16}{@{}l}{\textit{Four cameras $\cdot$ separate pose predictions}} \\
HeatFormer & 105.90 & 84.85 & 21.033 & 13.368 & 36.19 & 103.39 & 68.26 & 21.639 & 13.773 & 31.43 & 82.44 & 65.14 & 20.449 & 15.660 & 32.98 \\
\addlinespace[1.5pt]
\multicolumn{16}{@{}l}{\textit{Four cameras $\cdot$ shared SAM3DB meshes}} \\
Triangulation & 59.84 & 70.77 & 12.704 & 8.586 & 13.24 & 50.47 & 36.69 & 6.605 & 5.597 & 7.04 & 45.13 & 39.62 & 8.598 & 8.101 & 11.51 \\
Ray-Lateral Agreement & 58.12 & 69.81 & 12.218 & 8.065 & 12.15 & 49.88 & 36.11 & 6.391 & 5.331 & 6.81 & 44.58 & \underline{38.51} & 7.896 & 7.488 & 9.88 \\
EasyMoCap & 60.25 & 66.65 & \underline{5.941} & \underline{4.079} & 5.50 & 49.83 & 39.08 & \underline{3.409} & \underline{2.488} & 4.18 & 46.08 & 43.95 & 3.660 & 3.147 & 6.86 \\
\quad + 2D refinement & 62.64 & 67.81 & \textbf{5.661} & \textbf{4.058} & \underline{5.17} & 50.29 & 39.17 & \textbf{3.352} & \textbf{2.458} & 4.20 & 46.31 & 44.03 & 3.606 & 3.110 & 6.73 \\
Temporal fit & \underline{52.10} & \textbf{65.85} & 6.255 & 4.176 & 5.83 & \underline{39.71} & \underline{31.40} & 3.470 & 2.558 & \underline{4.12} & \underline{36.88} & \textbf{36.04} & \underline{3.489} & \textbf{3.054} & \underline{5.20} \\
\textbf{STOMP} & \textbf{52.09} & \underline{65.92} & 6.111 & 4.191 & \textbf{4.25} & \textbf{39.63} & \textbf{31.39} & 3.424 & 2.569 & \textbf{3.28} & \textbf{36.84} & \textbf{36.04} & \textbf{3.467} & \underline{3.061} & \textbf{4.38} \\
\bottomrule
\end{tabular*}
\end{table*}

At 20~Hz, all methods share 138,325 person-frames for one camera and 136,295 for four cameras, where we require at least two usable views.

We measure joint position and acceleration errors in world coordinates (W-MPJPE, W-Accel, 22 joints) and relative to the pelvis (MPJPE, Accel, 21 joints). Foot sliding (FS) averages the predicted 3D displacement of each heel or big toe over frame pairs where the corresponding reference point moves less than 10~mm~\cite{wham,gv}.

For three Human-M3 basketball clips~\cite{humanm}, we link YOLOX~\cite{yolox} detections across frames and views. We score 15 world and 14 pelvis-relative joints at recorded timestamps. Heel and toe references are unavailable.

\subsection{Implementation}
We freeze FlowHMR (\texttt{flowhmr\_latest}) for both the 20 Hz priors and the 30 Hz baseline resampled to 20 Hz (20 steps, unit guidance, seed zero, no postprocessing). We fit translations and 24 rotations in 6D~\cite{zhou} over 3--120 frames using 512 points per view and 250 Adam~\cite{adam} steps of size 0.003. We set $\lambda_s=0.12$ with one camera and 0.06 otherwise.

\subsection{Comparison with existing methods}
Table~\ref{tab:systems} groups methods by camera count. Within each setting, we separate methods that predict their own poses from those that use the same SAM3DB meshes.

\textbf{Monocular capture.}
We evaluate HMR 2.0~\cite{hmr}, WHAM~\cite{wham}, GVHMR~\cite{gv}, ExMR~\cite{exmr} and FlowHMR~\cite{flow} on the same tracks. We orient each global trajectory once per person-window. W-Accel and FS are independent of the trajectory origin. FlowHMR achieves the lowest errors on both metrics across all three groups.

STOMP achieves lower MPJPE than FlowHMR in all three groups. On badminton, MPJPE falls from 57.14 to 36.70~mm while FS rises from 4.40 to 5.72~mm/frame.

Fitting the FlowHMR translation to the image correspondences in each frame increases badminton FS to 21.29~mm/frame. This 2D fit moves both feet together, leaving the distance between them and MPJPE unchanged.

\textbf{Shared observations.}
The SAM 3D Body row reports joints regressed directly from the predicted meshes. For Init, we fit SMPL to the same meshes. SmoothNet~\cite{smoothnet} smooths the resulting joint trajectories, while our temporal fit optimizes pose and translation jointly. Averaged over sequences, adding the priors to this fit reduces W-MPJPE from 121.54 to 115.40 mm, W-Accel from 6.80 to 5.19 m/s$^2$ and FS from 14.66 to 6.99 mm/frame.

\textbf{Four cameras.}
We average HeatFormer~\cite{heatformer} predictions in world coordinates. Triangulation, Ray-Lateral Agreement~\cite{rla} and the body fits share SAM3DB projections. EasyMoCap~\cite{easy} triangulates BODY25 points and fits SMPL, optionally refining the fit in 2D. Our method has the lowest W-MPJPE and FS in all three groups. On Harmony4D, for example, W-MPJPE drops from 46.08~mm with EasyMoCap to 36.84~mm with our method. Most of this difference is already present in the temporal fit (36.88~mm). Across all sequences, the priors mainly reduce FS (4.96 to 4.00~mm/frame), with little change in W-MPJPE (40.52 to 40.48~mm).

\begin{table}[t]
\centering
\caption{Human-M3 basketball. We compare RGB-only reconstructions with 3D annotations from RGB and LiDAR. We score 5,812 of 8,255 person-frames and 4,580 triples at about 10~Hz. Units follow Table~\ref{tab:systems}.}
\label{tab:hoops}
\footnotesize
\setlength{\tabcolsep}{1pt}
\begin{tabular*}{\columnwidth}{@{\extracolsep{\fill}}lrrrr@{}}
\toprule
Method & W-MPJPE & MPJPE & W-Accel & Accel\\
\midrule
\multicolumn{5}{@{}l}{\textit{One camera}} \\
FlowHMR & -- & 73.38 & \textbf{5.653} & \textbf{5.193} \\
FlowHMR + 2D fit & \textbf{523.57} & 73.38 & 12.385 & \textbf{5.193} \\
Temporal fit & 555.00 & \underline{66.69} & 11.062 & \underline{5.369} \\
\textbf{STOMP} & \underline{540.67} & \textbf{66.67} & \underline{8.107} & 5.469 \\
\midrule
\multicolumn{5}{@{}l}{\textit{All cameras (3 or 4)}} \\
Triangulation & 189.99 & 68.00 & 12.889 & 7.552 \\
EasyMoCap & 228.63 & 104.17 & \textbf{7.887} & 6.208 \\
Temporal fit & \underline{179.71} & \textbf{57.61} & 8.561 & \textbf{5.399} \\
\textbf{STOMP} & \textbf{178.22} & \underline{57.75} & \underline{8.173} & \underline{5.409} \\
\bottomrule
\end{tabular*}
\end{table}

\textbf{Basketball on Human-M3.}
Relative to temporal fitting, the priors reduce W-Accel by 26.7\% with one camera and 4.5\% with three or four cameras (Table~\ref{tab:hoops}). Pelvis-relative acceleration error rises slightly. FlowHMR gives the lowest monocular W-Accel, while the full fit has lower MPJPE (66.67 vs.\ 73.38 mm). Cross-view identity errors contribute to the large world errors on this dataset.

\begin{table*}[t]
\centering
\caption{Effects of support and displacement on global motion. Root Vel. measures mean 3D pelvis velocity error (m/s) between consecutive frames. We retain the same 138,325 primary-view person-frames at every camera count and fix $\lambda_s=0.06$ wherever support is enabled. Other units follow Table~\ref{tab:systems}.}
\label{tab:timing}
\footnotesize
\setlength{\tabcolsep}{1pt}
\begin{tabular*}{\textwidth}{@{\extracolsep{\fill}}l*{4}{r}@{\hspace{6pt}}*{4}{r}@{\hspace{6pt}}*{4}{r}@{}}
\toprule
&\multicolumn{4}{c}{EgoHumans test}&\multicolumn{4}{c}{EgoHumans badminton}&\multicolumn{4}{c}{Harmony4D}\\
\cmidrule(lr){2-5}\cmidrule(lr){6-9}\cmidrule(lr){10-13}
Fit & W-MPJPE & Root Vel. & W-Accel & FS & W-MPJPE & Root Vel. & W-Accel & FS & W-MPJPE & Root Vel. & W-Accel & FS\\
\midrule
\multicolumn{13}{@{}l}{\textit{One camera}} \\
Temporal fit & 114.73 & 0.464 & 8.643 & 13.96 & 93.34 & 0.419 & 7.017 & 14.05 & 142.81 & 0.324 & 5.985 & 15.32 \\
Support only & 112.16 & 0.409 & 8.258 & 9.44 & 88.43 & 0.332 & 6.435 & \underline{7.63} & 140.54 & 0.258 & 5.148 & \underline{9.45} \\
Displacement only & \underline{108.59} & \underline{0.323} & \underline{7.276} & \underline{9.39} & \underline{86.21} & \underline{0.265} & \underline{5.187} & 10.36 & \underline{140.44} & \underline{0.225} & \underline{4.846} & 12.38 \\
\textbf{Both} & \textbf{108.19} & \textbf{0.316} & \textbf{7.129} & \textbf{7.09} & \textbf{84.10} & \textbf{0.242} & \textbf{4.855} & \textbf{6.47} & \textbf{139.46} & \textbf{0.221} & \textbf{4.769} & \textbf{9.00} \\
\midrule
\multicolumn{13}{@{}l}{\textit{Four cameras}} \\
Temporal fit & 55.61 & 0.238 & 6.379 & 5.94 & 40.84 & 0.141 & 3.550 & 4.24 & 37.46 & 0.141 & 3.552 & 5.39 \\
Support only & \underline{55.44} & \underline{0.234} & \underline{6.280} & \textbf{4.11} & \underline{40.72} & \underline{0.140} & \underline{3.511} & \underline{3.35} & \underline{37.38} & \underline{0.140} & \underline{3.529} & \underline{4.50} \\
Displacement only & 55.55 & 0.235 & 6.297 & \underline{5.80} & 40.76 & \textbf{0.139} & 3.514 & 4.21 & 37.44 & \underline{0.140} & 3.534 & 5.37 \\
\textbf{Both} & \textbf{55.42} & \textbf{0.232} & \textbf{6.229} & \textbf{4.11} & \textbf{40.66} & \textbf{0.139} & \textbf{3.490} & \textbf{3.34} & \textbf{37.36} & \textbf{0.139} & \textbf{3.518} & \textbf{4.49} \\
\bottomrule
\end{tabular*}
\end{table*}

\begin{figure}[t]
\centering
\includegraphics[width=\columnwidth]{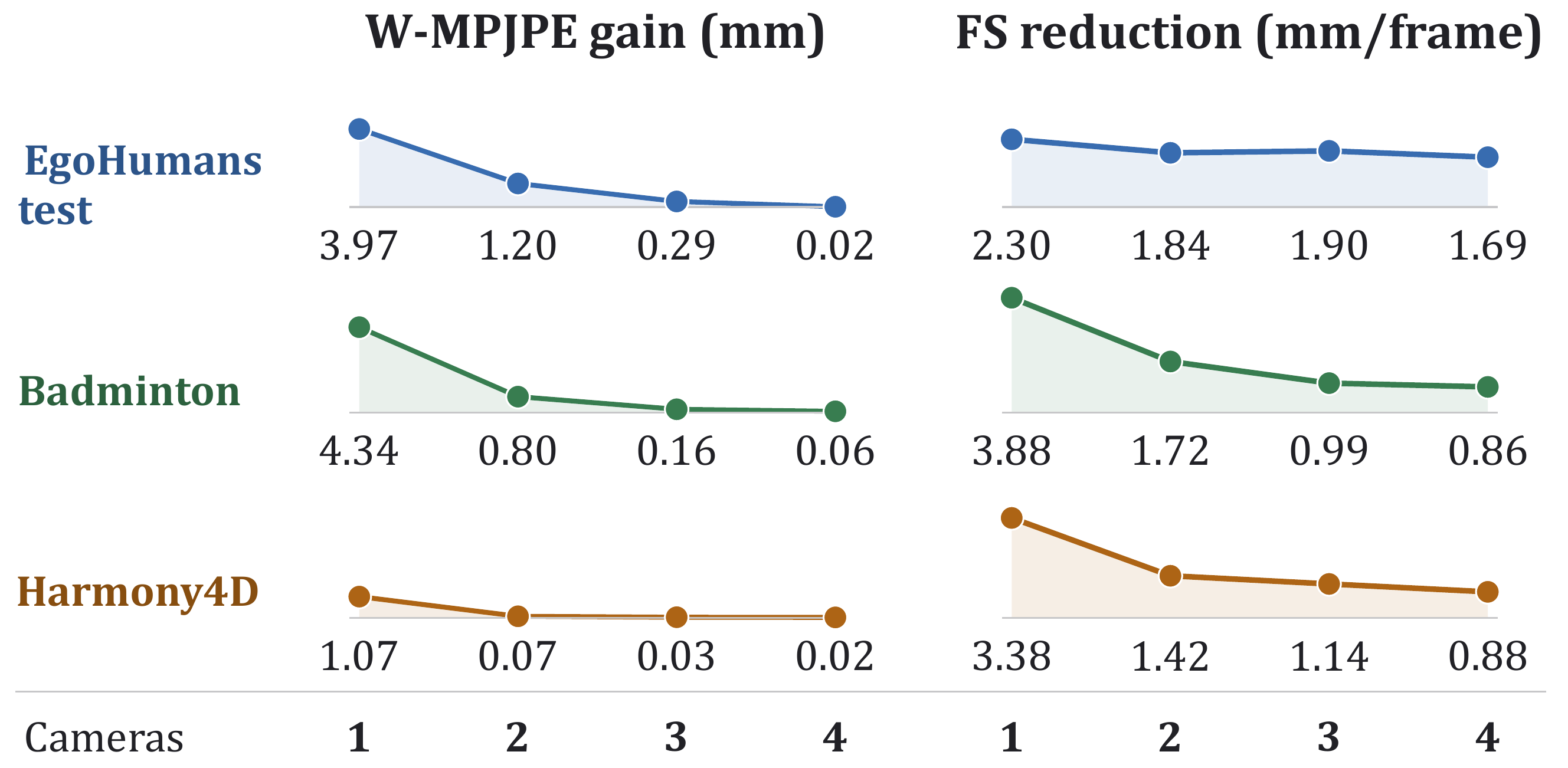}
\caption{Gains from combining both cues on the same tracks. Left, reduction in W-MPJPE (mm) over support alone. Right, reduction in sliding over displacement alone (mm/frame). Larger gains are better.}
\label{fig:timing}
\end{figure}

\begin{figure*}[t]
\centering
\includegraphics[width=\textwidth]{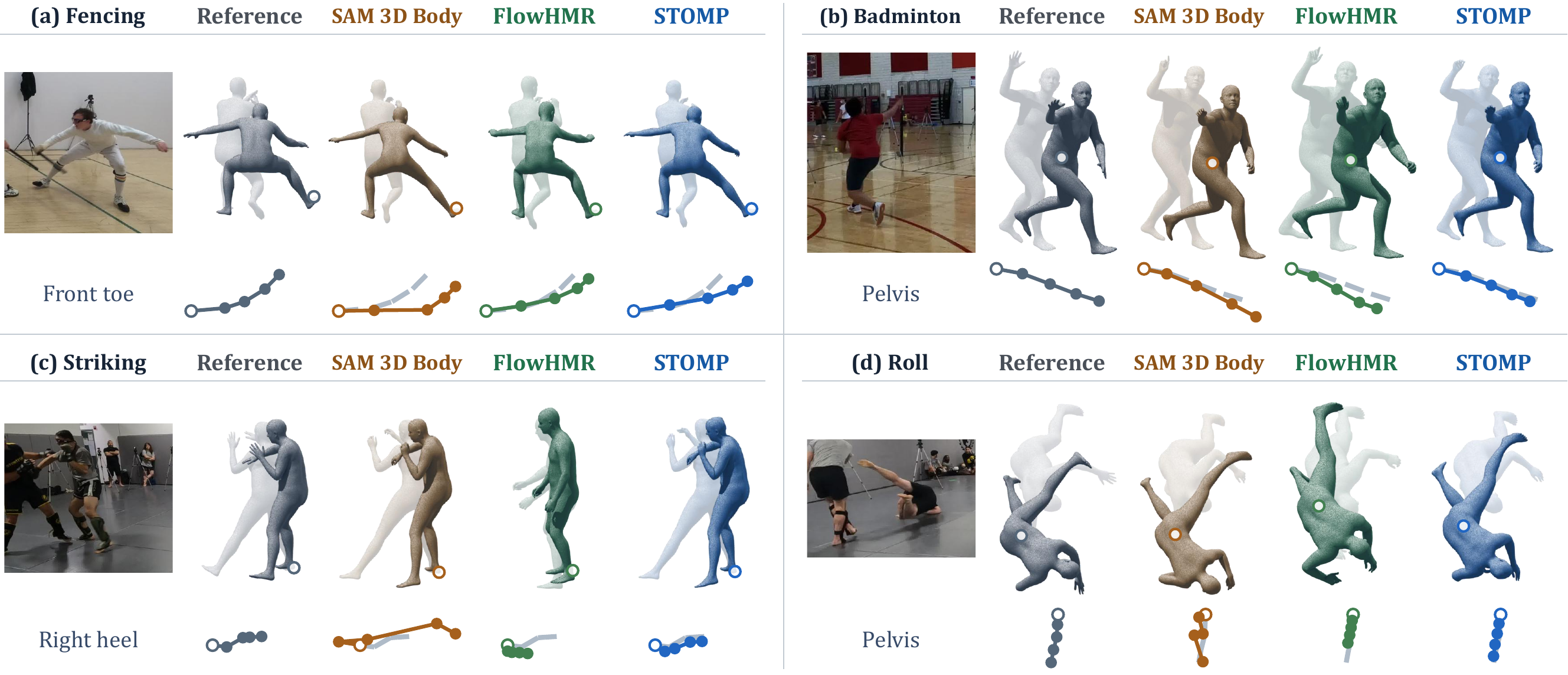}
\caption{Monocular capture rendered from a common viewpoint per action. Faded and solid meshes show the first and last of five frames, aligned at the initial pelvis. Each plot follows the circled point from its own starting position (open dot). Dots show consecutive frames. The dashed reference and all predictions share a scale within each action.}
\label{fig:motion}
\end{figure*}

\begin{table}[t]
\centering
\caption{Monocular results averaged over sequences. Smoothed SMPL provides support only, with zero predicted displacement. Units follow Table~\ref{tab:systems}.}
\label{tab:source}
\footnotesize
\setlength{\tabcolsep}{1pt}
\begin{tabular*}{\columnwidth}{@{\extracolsep{\fill}}llrrrrr@{}}
\toprule
Method & Motion source & W-MPJPE & MPJPE & W-Accel & Accel & FS\\
\midrule
Temporal fit & --- & 121.54 & \underline{49.69} & 6.798 & \textbf{3.623} & 14.66 \\
STOMP & Smoothed SMPL & 117.34 & 49.72 & 5.384 & 3.644 & \underline{7.82} \\
& GVHMR & \underline{116.34} & 49.70 & \underline{5.367} & 3.650 & 7.84 \\
& FlowHMR & \textbf{115.40} & \textbf{49.68} & \textbf{5.194} & \underline{3.640} & \textbf{6.99} \\
\bottomrule
\end{tabular*}
\end{table}

\begin{table}[t]
\centering
\caption{Monocular velocity error (m/s). Both variants take the median of local depth estimates. STOMP uses predicted pelvis motion to shift each estimate to the target frame. Wins count sequences where this shift reduces error.}
\label{tab:velocity}
\footnotesize
\setlength{\tabcolsep}{2pt}
\begin{tabular*}{\columnwidth}{@{\extracolsep{\fill}}lrrr@{}}
\toprule
Motion & w/o displacement & STOMP & Wins\\
\midrule
Pelvis in depth, fastest 10\% & 0.347 & \textbf{0.264} & 73/73\\
Pelvis in depth, remaining 90\% & 0.173 & \textbf{0.158} & 72/73\\
Moving foot ($\geq 1.5$ m/s) & 0.743 & \textbf{0.722} & 70/73\\
\bottomrule
\end{tabular*}
\end{table}

\subsection{Ablation Study}
\textbf{Support and displacement across views.} We vary the camera count on fixed tracks (Fig.~\ref{fig:timing}). In badminton, adding displacement to support reduces W-MPJPE by 4.34~mm with one camera and just 0.06~mm with four. With four cameras, adding support to displacement still reduces FS by 0.86~mm/frame.

In two-camera layouts, only the primary view is usable in 13.1\% of person-frames. These account for 93.7\% of the total W-MPJPE reduction from adding displacement. When both views are usable, the gain is just 0.05~mm.

Table~\ref{tab:timing} separates the two effects. In monocular badminton, support alone nearly halves FS, from 14.05 to 7.63 mm/frame. Displacement alone gives a lower pelvis velocity error than support alone (0.265 vs.\ 0.332 m/s). Combining them gives the lowest error on both measures.

\textbf{Source of motion priors.} Table~\ref{tab:source} compares three sources in the same solver. With support from smoothed SMPL meshes and $F_t-F_j=0$ in Eq.~(3), FS falls to 7.82~mm/frame. Both GVHMR~\cite{gv} and FlowHMR further reduce W-MPJPE. FlowHMR also lowers FS on every sequence, bringing the mean to 6.99 mm/frame.

To check whether lower FS comes at the expense of rapid foot motion, we measure 3D velocity error at reference foot speeds of at least 1.5~m/s. Replacing smoothed SMPL with FlowHMR reduces the mean error from 0.747 to 0.722~m/s, with gains on 68 of 73 sequences.

\textbf{Rapid motion in depth.} Table~\ref{tab:velocity} holds FlowHMR support fixed and varies only $F_t-F_j$ in Eq.~(3). We rank intervals by absolute reference pelvis speed along the optical axis in each layout. Predicted displacement reduces velocity error along this axis by 24\% in the fastest tenth and 9\% elsewhere.

Extending the median in Eq.~(3) to the whole track within each window raises W-MPJPE from 115.40 to 134.51~mm. The local estimate is more accurate on 70 of 73 sequences.

\subsection{Qualitative Results}
Our fit tracks the advancing toe in Fig.~\ref{fig:motion}(a) and keeps the heel nearly still in (c), where SAM3DB predicts substantial drift.

The pelvis trajectories in Fig.~\ref{fig:motion}(b,d) start at the same point, allowing us to compare both the distance and direction of travel. Each dot marks a successive frame, so wider spacing indicates faster motion. In badminton (b), our fit closely follows the direction and spacing of the reference points. During the roll (d), the pelvis travels a shorter distance in the FlowHMR reconstruction than in the reference. Our fit more closely reproduces the extent of the movement as the athlete turns over.

\section{Conclusion}
A motion model can identify the planted foot yet misjudge the length of a step. STOMP transfers support timing and local pelvis displacements while fitting the stride to the images. Displacements help most during rapid motion in depth with one camera. Support reduces sliding even when several views already locate the athlete accurately.

\section*{Acknowledgement}
This work was supported by the Beijing Natural Science Foundation (Grant No. L252171).

\section*{AI usage statement}
The authors used OpenAI Codex for code implementation, experimental analysis, drafting and editing the manuscript, and preparing tables and figures. An image generation model helped explore layouts for Fig.~\ref{fig:pipeline}. All meshes depict model outputs or reference reconstructions.
\IEEEtriggeratref{33}
\bibliographystyle{IEEEtran}
\bibliography{refs}
\clearpage
\onecolumn
\normalfont\normalsize
\setlength{\parindent}{0pt}\setlength{\parskip}{4pt}
\pagestyle{empty}
\definecolor{wash}{HTML}{F4F5F7}
\newcommand{\banner}[2]{%
{\small\color{sea}\textbf{SUPPLEMENTARY MATERIAL}\hfill Wang et al.\hfill #1 / 8}\par
{\color{ink}\hrule height .8pt}\vspace{7pt}
{\raggedright\fontsize{17}{20}\selectfont\bfseries\color{ink}#2\par}}
\newcommand{\captionline}[2]{\vspace{5pt}\par{\bfseries\color{sea}#1.\enspace}#2\par}
\newcommand{\heading}[1]{\par\vspace{4pt}{\large\bfseries\color{ink}#1\par}}
\newcommand{\starttable}[1]{\begingroup\small\renewcommand{\arraystretch}{1.055}\setlength{\tabcolsep}{3pt}\begin{tabular*}{\linewidth}{@{\extracolsep{\fill}}#1@{}}\toprule}
\newcommand{\finishtab}{\bottomrule\end{tabular*}\endgroup\par}
\hypersetup{pdftitle={STOMP: Selective Transfer of Motion Priors for Monocular and Multi-View Human Motion Capture (Supplementary Material)}}

\hypertarget{pg1}{}
\banner{1}{STOMP: Selective Transfer of Motion Priors\\for Monocular and Multi-View Human Motion Capture}
\hyperlink{pg2}{Implementation (2)} \quad \hyperlink{pg3}{Foot motion (3)} \quad \hyperlink{pg4}{Depth (4)} \quad \hyperlink{pg5}{Prior sources (5)} \quad \hyperlink{pg6}{Views (6)} \quad \hyperlink{pg7}{Comparisons (7--8)}
\heading{Evaluation protocol}
Table~1 compares methods on the same person-frames within each camera setting. Four-camera scoring requires at least two usable views. Table~3 retains the primary tracks even when only the primary camera observes a person.

We reserve three Harmony4D sequences for pilot runs. Each evaluation sequence has two nested camera layouts, starting with the first or middle camera in sorted order. Let $d_c$ point from the rig center to camera $c$ with unit length. At each step we select the additional view that maximizes $\det\sum_c(I-d_cd_c^\top)$ over the enlarged set. Only the primary video supplies motion priors. We resolve duplicate assignments and reciprocal identity swaps before fitting.
\captionline{Table S1}{Table~1 coverage by layout. E, B and H denote EgoHumans test, EgoHumans badminton and Harmony4D. Frames count person-frames. Pairs count consecutive observations of one person. Layouts can overlap.}
\starttable{llr rr rr}
&&&\multicolumn{2}{c}{Layout A}&\multicolumn{2}{c}{Layout B}\\
\cmidrule(lr){4-5}\cmidrule(lr){6-7}
Views & Set & Sequences & Frames & Pairs & Frames & Pairs\\\midrule
1 & E & 13 & 9,400 & 9,096 & 9,953 & 9,748\\
 & B & 24 & 31,333 & 30,751 & 33,555 & 33,019\\
 & H & 36 & 27,042 & 26,774 & 27,042 & 26,774\\
\midrule
4 & E & 13 & 8,425 & 8,092 & 9,532 & 9,236\\
 & B & 24 & 31,139 & 30,525 & 33,223 & 32,610\\
 & H & 36 & 27,004 & 26,715 & 26,972 & 26,674\\
\finishtab
We use the released SMPL fits from EgoHumans (Khirodkar et al., 2023) and Harmony4D (Khirodkar et al., 2024) as reference. We exclude intervals crossing window or track boundaries. Velocities use consecutive pairs and accelerations use consecutive triples. Table~1 uses 136,162 pairs and 133,999 triples with one camera and 133,852 pairs and 131,478 triples with four.
\heading{Foot sliding}
Following \href{https://arxiv.org/abs/2312.07531}{WHAM} and \href{https://arxiv.org/abs/2409.06662}{GVHMR}, we measure 3D displacement at 20 Hz for each heel and big toe (SMPL vertices 3216, 3387, 6617 and 6787, or corresponding landmarks). If a reference point moves less than 10 mm in one frame, its predicted displacement magnitude enters FS (mm/frame). A planted heel can therefore contribute to FS even as the toe lifts. On these intervals the reference points themselves move 5.92 mm/frame on average in the monocular set. FS measures motion magnitude, so even a stationary prediction scores zero. We average within each layout, then across layouts and sequences with equal weight.

\heading{Runtime from cached observations}
\captionline{Table S2}{Seconds per window. Prep includes loading, validation and storage. Gen and Support cover generation and weight extraction. Total includes fitting and excludes Direct, which times full FlowHMR at 30 Hz separately. Peak gives maximum GPU memory allocated by PyTorch for our pipeline in MiB.}
\starttable{rrrrrrrrrr}
Frames & People & Views & Prep & Gen & Support & Fit & Total & Direct & Peak\\\midrule
96 & 1 & 1 & 0.62 & 1.02 & 0.37 & 8.97 & 11.15 & 1.36 & 1946\\
96 & 1 & 4 & 0.58 & 1.01 & 0.45 & 10.82 & 12.80 & 1.24 & 1946\\
120 & 2 & 1 & 0.94 & 2.07 & 0.67 & 18.55 & 22.10 & 2.55 & 1955\\
120 & 2 & 4 & 1.06 & 2.06 & 0.52 & 24.12 & 27.74 & 2.58 & 1955\\
\finishtab
We time generation on one RTX 4090 and fitting on three Xeon Gold 5118 CPU threads, starting from cached features, tracks, surface targets and initial bodies. Timings end before depth refinement and track placement.
We report medians over three warm runs with GPU synchronization. Fitting accounts for most of the time.
\newpage
\hypertarget{pg2}{}
\banner{2}{From visual observations to a depth correction}
\heading{Observations and initialization}
We sample at 20 Hz. Dynamic programming balances agreement across calibrated views (50 px BODY25 tolerance) and pelvis continuity. We fuse compatible pelvis rays and interpolate missing initial poses. Missing views supply no image targets.

Each view provides 512 projected SAM 3D Body (Yang et al., 2026) surface targets with barycentric matches on SMPL. We normalize both terms in Eq.~(5) by the total point weight for that view over the window, with a minimum denominator of one. Missing points have zero weight. Midpoint penalties require valid triples.

\heading{Support estimation and transfer}
We use the rear quarter and front half of each foot on the mesh predicted by \href{https://arxiv.org/abs/2610.03691}{FlowHMR}. For interval $[t-1,t]$, we median-filter the regional 75th percentile of vertex speeds over three intervals. With a valid floor, the first two frames and last frame receive zero weight.

A frame qualifies if any region moves at 0.25 m/s or less. We require at least $\min(20,\max(3,\lfloor T/3\rfloor))$ such frames in a window of length $T$. The local floor is the median of the lowest mesh heights in those frames along the vertical axis of the motion model ($Y$ for FlowHMR). In Eq.~(1), $\mathcal H=[-3,5]$ cm and $v_{\max}=1$ m/s. In Eq.~(2), $b_{itk}=a_k q_{itr(k)}$, where $a_k=1$ for the heel and $1/2$ for each forefoot point. The speed scale is $v_s=0.15\sqrt{3}$ m/s.
Floor estimation fails in 320 of 2,303 FlowHMR person-windows. We then use uniform weights and set $w_t=0$. Pelvis displacements remain available.

\heading{Spatial tolerances and regularization}
For each box we use a pixel tolerance $S$ of 0.5\% of its diagonal, with a minimum of one pixel. To obtain $\ell_t$, we multiply $S$ by initial pelvis depth (at least 0.1 m), divide by horizontal focal length and average over valid views, falling back to the primary view. We use a Huber transition of 2.5. In Eq.~(6), $\ddot R_t=-2D_t R/\Delta t^2$. Joint midpoint regularization requires four frames.

For a single camera, $d_{tj}$ denotes the change from initialization in the optical-axis component of the pelvis-relative offset $X_{tj}$. With the three-frame binomial kernel $g=[1,2,1]/4$ and $\kappa=2.5$, we use
\[
 L_{\rm depth}=\left\langle\rho\!\left(\frac{|(g*d_j)_t|}{\kappa\ell_t}\right)\right\rangle .
\]
With multiple cameras this term is zero. For rotation $U_{tj}$, let $\theta_{tj}$ denote the angle from initialization and $\omega_{tj}=\log(U_{tj}^{\top}U_{t+1,j})/\Delta t$ the angular velocity vector. With forward difference $\Delta$, we use
\[
 L_{\rm rot}=\lambda_\theta\langle\theta_{tj}^2\rangle+
 \left\langle\|\Delta\omega_{tj}/\Delta t\|^2/\sigma_j^2\right\rangle .
\]
The root rotation is global and all other rotations are local. In meters, radians and seconds, $\lambda_\theta=0.5/0.30^2$, $\lambda_r=1.25\times10^{-4}$ and $\sigma_j$ is 100 rad/s$^2$ at the root and 200 elsewhere.

\heading{Window boundaries and depth refinement}
For each frame in overlapping windows, we take the prediction farthest from a window boundary. Ties favor the earlier window. Eq.~(3) uses up to five frames on either side at 20 Hz, or the same 0.25 s radius at the original Human-M3 timestamps. In Eq.~(4), $\epsilon$ is float32 machine epsilon. We use only valid triples.
\heading{Sensitivity to a change in depth}
Let $J_{tvi}$ and $e_{tvi}$ be the translation Jacobian and residual norm for point $i$, both divided by $S$. For $T$ frames, $A$ people, $K$ cameras, primary view $v_0$ and $N_v$ valid samples per view over the window, we use
\[
 h_t=\frac{L^2 TA}{K}\sum_{v\ne v_0}
 \frac{1}{\max(1,N_v)}
 \sum_{i\ {\rm valid}}\min(1,2.5/e_{tvi})\,\|J_{tvi}d_t\|^2 .
\]
Only the position term contributes to sensitivity. We use unit weight at zero residual. The factor $TA$ converts the view average to a per-person, per-frame sum.
\newpage
\hypertarget{pg3}{}
\banner{3}{Foot stability and fast movement}
\heading{Distributing the foot penalty over time}
During push-off, both the planted forefoot and the rising heel can be close to the floor. We compare binary and graded support with uniform damping as a control (Eq.~(2)). Let $m$ indicate that the predicted region lies within $[-3,5]$ cm of the estimated floor and let $s$ be its predicted speed. For $v_{\max}=1$ m/s,
\[
  q_{\rm uniform}=1,\qquad
  q_{\rm binary}=m\,\mathbf{1}\{s\leq v_{\max}\},\qquad
  q_{\rm graded}=m\,\max(1-s/v_{\max},0).
\]
All variants use the same $\lambda_s$ per camera setting and normalize over the window. Smoothed SMPL uses the graded rule on smoothed initial meshes in place of FlowHMR.
\captionline{Table S3}{All rows use FlowHMR pelvis displacements. \emph{None} omits the foot penalty. \emph{Off} sets $w_t=0$ in Eq.~(4).}
\starttable{rllrrrrr}
Views & Fit weights & Coupling & W-MPJPE & MPJPE & W-Accel & Accel & FS\\\midrule
1 & None & Off & 116.94 & 49.69 & 5.39 & 3.62 & 11.18\\
 & Uniform & Off & 116.18 & 49.75 & 4.99 & 3.61 & 8.54\\
 & Binary & Off & 115.37 & 49.69 & 5.10 & 3.66 & 8.20\\
 & Graded & Off & 115.33 & 49.68 & 5.08 & 3.64 & 7.94\\
 & Smoothed SMPL & Off & 116.09 & 49.72 & 5.15 & 3.64 & 8.48\\
 & Binary & Binary & 115.62 & 49.69 & 5.48 & 3.66 & 7.25\\
 & Graded & Graded & 115.40 & 49.68 & 5.19 & 3.64 & 6.99\\
\midrule
4 & None & Off & 40.49 & 39.82 & 3.93 & 3.09 & 4.92\\
 & Uniform & Off & 40.43 & 39.82 & 3.90 & 3.09 & 4.23\\
 & Binary & Off & 40.48 & 39.84 & 3.93 & 3.11 & 4.08\\
 & Graded & Off & 40.47 & 39.83 & 3.92 & 3.10 & 3.99\\
 & Smoothed SMPL & Off & 40.48 & 39.83 & 3.92 & 3.10 & 4.02\\
 & Binary & Binary & 40.49 & 39.84 & 3.94 & 3.11 & 4.09\\
 & Graded & Graded & 40.48 & 39.83 & 3.92 & 3.10 & 4.00\\
\finishtab

Coupling reduces FS by 0.95 mm/frame with one view and changes it by just 0.01 with four. Stronger support also has a cost. Doubling $\lambda_s$ from 0.06 to 0.12 in the four-camera fit lowers FS from 4.00 to 3.63 but increases pelvis-relative acceleration error on 70 of 73 sequences.
\heading{Accuracy during fast foot motion}
FS measures stability only when the reference foot point barely moves. We also evaluate each foot when its reference center moves at least 1.5 m/s. The center is the mean of the heel and two forefoot points. For reference velocity $v$ and prediction $\hat v$, we measure velocity error $\|\hat v-v\|$ and signed error $(\hat v-v)^\top v/\|v\|$. Negative values indicate underestimation along the direction of travel.
\captionline{Table S4}{We score 45,689 fast foot intervals and 159,193 intervals for FS. Removing the displacement prior retains FlowHMR support and depth refinement. Binary uses discrete support in both stages.}
\starttable{lrrr}
Method & Velocity error (m/s) & Signed error (m/s) & FS (mm/frame)\\\midrule
Temporal fit & 0.841 & -0.092 & 14.66\\
STOMP (smoothed SMPL) & 0.747 & -0.147 & 7.82\\
w/o displacement prior & 0.743 & -0.128 & 7.14\\
Binary & 0.742 & -0.095 & 7.25\\
Graded & 0.722 & -0.113 & 6.99\\
\finishtab
Replacing smoothed SMPL with FlowHMR reduces velocity error on 68 of 73 sequences and brings the signed error closer to zero. The shortfall along the direction of travel is still greater than for the temporal fit.
\newpage
\hypertarget{pg4}{}
\banner{4}{Local displacement and direct trajectory fusion}
A constant translation can place a predicted trajectory in the scene, but it cannot correct an error in how far the athlete travels. We compare transferring the entire trajectory with transferring local displacements. All methods in Table~S5 start from the same monocular support fit and use the same oriented FlowHMR prediction. They change only the translation, so MPJPE and pelvis-relative acceleration error remain fixed.

\heading{Aligning a generated trajectory}
Let $R_t$ be the fitted pelvis and $F_t$ the predicted pelvis. Within each continuous segment of a person track in a fitting window, we estimate the least-squares translation $\bar e=\mathrm{mean}_t(R_t-F_t)$. Direct fusion places the body at
\[
   (1-\alpha)R_t+\alpha(F_t+\bar e).
\]
At $\alpha=1$ the generated trajectory determines all displacements. The fit still determines articulation. No reference positions enter alignment. We retain the support fit where the primary observation is missing.

\heading{Aligning local motion}
For a fixed camera, the target in Eq.~(3) can be written as
\[
  Z(F_t)+\operatorname{median}_{j\in\mathcal N_t}\big[Z(R_j)-Z(F_j)\big].
\]
A local median lets the offset between the two trajectories change over time. To isolate this choice, we expand $\mathcal N_t$ to the entire continuous segment, keeping the viewing ray, support coupling and solver fixed. Without the displacement prior, we keep the local neighborhood and set $F_t-F_j=0$.

\captionline{Table S5}{Monocular trajectory transfer. Fast and Other report mean absolute pelvis velocity error along the optical axis (m/s). Fast covers the top decile of absolute reference speed along this axis in each layout (13,677 pairs). Other columns use the units of Table~1.}
\starttable{lrrrrr}
Method & W-MPJPE & W-Accel & FS & Fast & Other\\\midrule
Direct fusion (25\%) & 117.82 & 5.568 & 7.077 & 0.306 & 0.184\\
Direct fusion (50\%) & 125.12 & 5.154 & 7.555 & 0.282 & 0.154\\
Direct fusion (75\%) & 137.06 & 4.890 & 8.712 & 0.283 & 0.138\\
Direct replacement & 152.22 & 4.844 & 10.402 & 0.312 & 0.139\\
\midrule
Whole segment & 134.51 & 5.160 & 7.821 & 0.323 & 0.149\\
w/o displacement prior & 116.50 & 5.324 & 7.136 & 0.347 & 0.173\\
Local displacement & 115.40 & 5.194 & 6.988 & 0.264 & 0.158\\
\finishtab
Local alignment lowers W-MPJPE on 70 of 73 sequences relative to whole-segment alignment. The latter gives slightly lower W-Accel and fewer pelvis errors above 2 m (194 vs.\ 218 person-frames). With local alignment, predicted displacement reduces the shortfall in fast motion along the optical axis from 0.201 to 0.136 m/s.

\heading{Consistency across sequences}
\captionline{Table S6}{Mean error reduction relative to each control. We average the two layouts per sequence and resample the 73 paired sequences with replacement 20,000 times. We report percentile intervals and the number of sequences with lower error.}
\starttable{llrrr}
Control & Error & Reduction & 95\% interval & Wins\\\midrule
STOMP (smoothed SMPL) & W-MPJPE (mm) & 1.940 & [1.612, 2.290] & 72\\
 & W-Accel (m/s$^2$) & 0.190 & [0.157, 0.223] & 66\\
 & FS (mm/frame) & 0.833 & [0.698, 0.981] & 73\\
\midrule
w/o displacement prior & Fast (m/s) & 0.083 & [0.074, 0.093] & 73\\
 & Other (m/s) & 0.015 & [0.013, 0.017] & 72\\
\finishtab
\newpage
\hypertarget{pg5}{}
\banner{5}{Motion source and kinematic regularization}

Without a motion model (Table~4), we smooth the initial meshes with $[1,4,6,4,1]/16$ to estimate support and set predicted displacement to zero. Switching only the support source to FlowHMR reduces monocular FS from 7.82 to 7.14 mm/frame. Adding predicted displacement lowers W-MPJPE from 116.50 to 115.40 mm and FS to 6.99.

We also exchange the two predictions between models. We resample static-camera GVHMR from 30 to 20 Hz and align hips and shoulders once per window. Floor estimation fails in 404 of 2,303 person-windows.
\captionline{Table S7}{Support supplies both the regional weights and the coupling in Eq.~(4). Off skips depth refinement. Visual depth uses the median of unshifted depths without a displacement prior. Units follow Table~1.}
\starttable{rllrrrrr}
Views & Support & Displacement & W-MPJPE & MPJPE & W-Accel & Accel & FS\\\midrule
1 & GVHMR & Off & 118.72 & 49.70 & 6.32 & 3.65 & 8.88\\
 &  & Visual depth & 117.10 & 49.70 & 5.45 & 3.65 & 7.93\\
 &  & GVHMR & 116.34 & 49.70 & 5.37 & 3.65 & 7.84\\
 &  & FlowHMR & 115.89 & 49.70 & 5.30 & 3.65 & 7.73\\
 & FlowHMR & Off & 117.77 & 49.68 & 6.12 & 3.64 & 7.66\\
 &  & Visual depth & 116.50 & 49.68 & 5.32 & 3.64 & 7.14\\
 &  & GVHMR & 115.77 & 49.68 & 5.25 & 3.64 & 7.08\\
 &  & FlowHMR & 115.40 & 49.68 & 5.19 & 3.64 & 6.99\\
\midrule
4 & GVHMR & Off & 40.50 & 39.84 & 3.96 & 3.10 & 4.12\\
 &  & Visual depth & 40.51 & 39.84 & 3.94 & 3.10 & 4.10\\
 &  & GVHMR & 40.49 & 39.84 & 3.93 & 3.10 & 4.11\\
 &  & FlowHMR & 40.48 & 39.84 & 3.93 & 3.10 & 4.10\\
 & FlowHMR & Off & 40.49 & 39.83 & 3.95 & 3.10 & 4.01\\
 &  & Visual depth & 40.51 & 39.83 & 3.93 & 3.10 & 4.00\\
 &  & GVHMR & 40.48 & 39.83 & 3.93 & 3.10 & 4.01\\
 &  & FlowHMR & 40.48 & 39.83 & 3.92 & 3.10 & 4.00\\
\finishtab

With GVHMR displacement fixed, FlowHMR support lowers monocular FS from 7.84 to 7.08.
\heading{Temporal regularization of joint motion}

Let $u$ denote pelvis acceleration divided by $s=2\ell_t/\Delta t^2$, and $v_j$ the acceleration of joint $j$ relative to the pelvis divided by the same scale. Write $H(x)=\rho(\|x\|)$ and average over 21 joints. The three joint penalties are
\[
\underbrace{\langle H(u+v_j)\rangle_j}_{\text{World}}
\qquad
\underbrace{H(u)+\langle H(v_j)\rangle_j}_{\text{Split}}
\qquad
\underbrace{\langle H(v_j)\rangle_j}_{\text{Relative}} .
\]
All retain the separate pelvis penalty in the main paper. Within the quadratic region, World adds $\|u\|^2/2+u^\top\langle v_j\rangle_j$ to Relative. Split retains the first term and drops the cross term. Outside this region, the robust weights can also differ.
\captionline{Table S8}{The same 21 joints and robust loss with both cues enabled. The explicit pelvis coefficient is fixed. World and Split also penalize translation through the joint term.}
\starttable{rlrrrr}
Views & Penalty & W-MPJPE & MPJPE & W-Accel & Accel\\\midrule
1 & World & 116.63 & 50.03 & 4.946 & 4.088\\
 & Split & 117.00 & 49.75 & 4.792 & 3.651\\
 & Relative & 115.40 & 49.68 & 5.194 & 3.640\\
\midrule
4 & World & 40.436 & 39.88 & 3.733 & 3.112\\
 & Split & 40.496 & 39.94 & 3.781 & 3.135\\
 & Relative & 40.477 & 39.83 & 3.924 & 3.100\\
\finishtab

In one view, separating joint motion from translation improves pelvis-relative acceleration at the expense of world acceleration. With four views, the W-MPJPE difference is below 0.1 mm.
\newpage
\hypertarget{pg6}{}
\banner{6}{When additional cameras resolve depth}
\heading{Additional cameras limit the depth update}
Free ignores secondary views in the depth update ($h_t=0$). Angle also sets $h_t=0$ and scales the target by the minimum squared cosine between the primary ray and each available ray, including itself. Our update uses the projection sensitivity on p.~2.
\captionline{Table S9}{Four cameras on the fixed tracks of Table~3. We report W-MPJPE (mm) before and after depth refinement.}
\starttable{lrrr}
Method & EgoHumans test & Badminton & Harmony4D\\\midrule
Support fit & 55.44 & 40.72 & 37.38\\
Free & 56.39 & 41.14 & 37.68\\
Angle & 55.46 & 40.67 & 37.37\\
STOMP & 55.42 & 40.66 & 37.36\\
\finishtab
\captionline{Table S10}{Two-camera layouts. W-MPJPE is pooled over person-frames. Used counts accepted views. Shift measures only the mean absolute ray correction (mm).}
\starttable{rlrrrrrr}
Cameras & Used & Frames & Support fit & Free & Angle & STOMP & Shift\\\midrule
2 & 1 & 18,098 & 111.28 & 106.69 & 106.76 & 106.87 & 14.55\\
 & 2 & 118,299 & 46.69 & 46.94 & 46.65 & 46.64 & 0.37\\
 & No primary & 1,928 & 190.10 & 191.58 & 190.60 & 190.21 & 0.00\\
\finishtab
Primary-only frames account for 13.1\% of the sample and 93.7\% of the summed reduction in W-MPJPE from the support fit to the full method. Each variant estimates its own track translation. A frame without a primary observation receives no ray update but can inherit the translation from other frames in its track.

With both views available, an unrestricted update increases mean W-MPJPE from 46.69 to 46.94 mm. The angle and sensitivity rules both keep it below 46.66 mm. Across the layouts in Fig.~3, transferring both cues reduces W-MPJPE by 5.85, 1.14, 0.36 and 0.14 mm from one through four cameras. FS falls by 6.83, 2.39, 1.43 and 1.06 mm/frame.
\heading{Beyond four views}
We extend the same layouts on the first sequence in each of eleven activity groups. We keep the primary video fixed, add cameras as on p.~1 and recompute each fit and track translation. The full rigs have 8 to 22 external cameras. For tagging and assembly, eight cameras already cover the full rig.
\captionline{Table S11}{Same 20,994 person-frames, 20,669 pairs, 20,344 triples and 24,751 eligible foot-point intervals per setting. Used gives the mean number of views retained per person-frame, averaged over layouts and sequences. Other units follow Table~1.}
\starttable{rrlrrrrr}
Views & Used & Method & W-MPJPE & MPJPE & W-Accel & Accel & FS\\\midrule
4 & 3.66 & Temporal fit & 45.662 & 47.42 & 4.405 & 3.422 & 5.617\\
 &  & + Both & 45.595 & 47.43 & 4.330 & 3.426 & 4.420\\
\midrule
8 & 7.17 & Temporal fit & 42.147 & 46.23 & 4.266 & 3.379 & 5.458\\
 &  & + Both & 42.138 & 46.23 & 4.200 & 3.382 & 4.350\\
\midrule
All & 15.70 & Temporal fit & 40.500 & 45.33 & 4.316 & 3.435 & 5.407\\
 &  & + Both & 40.488 & 45.33 & 4.234 & 3.434 & 4.315\\
\finishtab
All eleven sequences improve in W-MPJPE from four to eight cameras. Support lowers FS on every sequence at all three camera counts. More views alone do not ensure steadier feet. In the hugging sequence, W-MPJPE falls from 92.20 to 86.89 mm from four to all views, but FS rises from 6.95 to 11.29 mm/frame.
\newpage
\hypertarget{pg7}{}
\banner{7}{Matching inputs and track placement}
\heading{Monocular inputs}
We apply the same track corrections and gap interpolation to the outputs of SAM3DB, HMR 2.0 and WHAM. GVHMR uses the same boxes, 17 projected SAM3DB keypoints and HMR 2.0 features. ExMR uses its own SAM3DB features in static-camera mode without odometry or ground snapping. We map its SMPL-X outputs to SMPL. Calibrated extrinsics place camera predictions in the scene.

SmoothNet uses 32-frame SPIN weights on pelvis-relative joints in meters. We average stride-one outputs and restore the pelvis smoothed by the five-frame kernel on p.~5. Shorter tracks retain their initial offsets (7,747 person-frames).
\heading{Placing a continuous track in the scene}
Given camera $P$ and SAM3DB projection $u$ of each shoulder, elbow, wrist, hip, knee and ankle $X$, we estimate translation $\delta$ by least squares on $(P_{1:2}-uP_3)[X+\delta,1]^\top$ over valid points. Votes require full rank and at least two views. We take the coordinatewise median over each continuous fitted track across windows, including unscored frames. Gaps split tracks. Tracks without votes stay fixed. One offset moves all joints and shoe points.

On the four-camera tracks in Table~1, placement reduces W-MPJPE from 45.52 to 40.52 mm for the temporal fit and from 45.48 to 40.48 mm with both cues. A constant translation preserves all within-track displacements.

HeatFormer (Matsubara and Nishino, 2025) uses four iterations with centered crops of side $\max(w,h)$ at both resolutions. After ScoreFuse we average world joints and foot points across views.
\heading{Matching the initial body for EasyMoCap}
\captionline{Table S12}{On 136,156 person-frames we compare W-MPJPE before and after independent track placement for each fit. EasyMoCap uses SAM3DB projections. Table~1 reports EasyMoCap before placement.}
\starttable{llrrrrr}
Setup & Stage & Before & After & MPJPE & W-Accel & Accel\\\midrule
Original windows & 3D & 49.754 & 45.853 & 46.34 & 3.984 & 3.096\\
 & + 2D & 50.449 & 46.385 & 46.61 & 3.888 & 3.064\\
\addlinespace[2pt]
Matched windows & 3D & 49.822 & 45.954 & 46.58 & 3.990 & 3.100\\
 & + 2D & 50.373 & 46.335 & 46.85 & 3.887 & 3.065\\
\addlinespace[2pt]
Shared body & 3D & 48.672 & 45.030 & 44.31 & 4.037 & 3.173\\
 & + 2D & 49.373 & 45.557 & 44.69 & 3.939 & 3.135\\
\addlinespace[2pt]
Shared body, 512 points & 3D & 51.259 & 47.949 & 47.99 & 4.259 & 3.411\\
 & + 2D & 51.428 & 48.022 & 48.06 & 4.127 & 3.340\\
\midrule
Our fit & Temporal & 45.429 & 40.428 & 39.74 & 3.975 & 3.091\\
 & Both cues & 45.391 & 40.387 & 39.76 & 3.924 & 3.100\\
\finishtab
We first match the fitting windows, then give both methods the same initial poses, translations and shapes. For 512 surface samples we scale the observation sums by $25/512$. With identical placement, the 3D EasyMoCap fit with shared initialization reaches 45.03 mm, compared with 40.39 mm for our full fit.

\textbf{Independent detections.} With OpenPose BODY25 at $576\times368$ and one-to-one box matching, EasyMoCap with 2D refinement and our fit score 85.93 and 39.99 mm W-MPJPE on 135,503 common person-frames.
\newpage
\hypertarget{pg8}{}
\banner{8}{Short clips and automatic tracking}
\heading{MAMMA on four synchronized views}
To match the temporal context of MAMMA (Cuevas-Velasquez et al., 2026), we rerun our method on 13 clips of 12 frames at 20 Hz. We keep the camera assignments and tracks fixed and estimate shape, motion priors, pose and translation within each clip. MAMMA uses its released solver with temporal and interaction terms. Triangulation uses MammaNet landmarks alone.
We select the first eligible window per dataset and person-count group, then add six windows from other activities. We require stable identities, fixed extrinsics and complete instance predictions across four views.
We map MAMMA output from SMPL-X to SMPL and score the same 22 joints and four foot points over 312 person-frames. Twelve clips contain eligible FS samples.
\captionline{Table S13}{We average windows equally. Position errors are in mm, acceleration errors in m/s$^2$ and FS in mm/frame. The standard fit uses our original windows, scored on the same frames.}
\starttable{llrrrrr}
Windows & Method & W-MPJPE & MPJPE & W-Accel & Accel & FS\\\midrule
All thirteen & MammaNet + triangulation & 56.54 & 53.33 & 15.13 & 14.60 & --\\
 & MAMMA (12 frames) & 44.85 & 44.31 & 5.81 & 3.22 & 10.17\\
 & STOMP (12 frames) & 35.10 & 35.47 & 3.54 & 2.78 & 4.30\\
 & STOMP (standard) & 34.93 & 34.96 & 3.48 & 2.77 & 4.36\\
\finishtab

With the same 12 frames, our fit has lower W-MPJPE and W-Accel than MAMMA in all 13 clips and lower FS in all 12 eligible clips. Longer context slightly lowers W-MPJPE but increases FS.
\heading{Human-M3 basketball across fitting stages (Table~2)}
Human-M3 provides 3D joints from manually reviewed SMPL fits to multiview 2D poses and LiDAR point clouds. We use only RGB images and camera calibration for reconstruction. We start with \href{https://arxiv.org/abs/2107.08430}{YOLOX (Ge et al., 2021)} detections on all three Human-M3 basketball test clips (Fan et al., 2023). We link boxes by overlap over time. For multiview fitting we associate players across cameras using pelvis rays and estimated depth. We use camera 0 alone for monocular fitting and all cameras for multiview fitting. Both basketball1 splits have four cameras and basketball2 has three. Camera 0 supplies both cues in both settings. At each video timestamp (about 10 Hz), we interpolate the 20 Hz pelvis trajectory and use the closest support estimate. Our multiview fits include track placement.

\captionline{Table S14}{Scores use 5,812 shared person-frames out of 8,255. Available gives each method's matched frame count before intersection. Position and acceleration errors follow Table~2.}
\starttable{llrrrrr}
Views & Method & Available & W-MPJPE & MPJPE & W-Accel & Accel\\\midrule
1 & FlowHMR (30 Hz) & 6,303 & -- & 73.38 & 5.653 & 5.193\\
 & FlowHMR + 2D fit & 6,303 & 523.57 & 73.38 & 12.385 & 5.193\\
 & Temporal fit & 6,303 & 555.00 & 66.69 & 11.062 & 5.369\\
 & Support only & 6,303 & 539.99 & 66.67 & 9.686 & 5.469\\
 & Both cues & 6,303 & 540.67 & 66.67 & 8.107 & 5.469\\
\midrule
3--4 & Triangulation & 5,817 & 189.99 & 68.00 & 12.889 & 7.552\\
 & EasyMoCap & 6,166 & 228.63 & 104.17 & 7.887 & 6.208\\
 & Temporal fit & 6,303 & 179.71 & 57.61 & 8.561 & 5.399\\
 & Support only & 6,303 & 178.56 & 57.75 & 8.332 & 5.409\\
 & Both cues & 6,303 & 178.22 & 57.75 & 8.173 & 5.409\\
\finishtab

We use projected reference boxes only for scoring. We pool 5,139 pairs and 4,580 triples. We compute acceleration as the difference of consecutive 3D velocities divided by the mean of the two elapsed times. Triples require an uninterrupted track, identity and window.

Our multiview W-MPJPE is 178.22 mm on the common set and 216.14 mm on all 6,303 matched frames. In a separate check using projected reference boxes, 186 of the 229 common frames with pelvis error above 1 m have conflicting player identities across views. The remaining 43 have at least one unverified match.

\end{document}